\documentclass[10pt,twocolumn,letterpaper]{article}

\usepackage{cvpr}
\usepackage{graphicx}
\usepackage{amsmath}
\usepackage{amssymb}
\usepackage{booktabs}
\usepackage{multirow}
\usepackage{makecell}
\usepackage{algorithm}
\usepackage{algpseudocode}
\usepackage[numbers,sort&compress,square,comma]{natbib}
\usepackage[pagebackref=false,breaklinks=true,colorlinks,allcolors=cvprblue]{hyperref}

\algrenewcommand\algorithmicrequire{\textbf{Input:}}
\algrenewcommand\alglinenumber[1]{\footnotesize #1:}

\title{How Far Next: Interaction-Guided Adaptive Action Chunking\\
for Vision-Language-Action Policies}

\author{
Ruoyu Wang \qquad Mingyu Ma \qquad Xintong Liu \qquad Shengyao Zhou\\
Ying Wang \qquad Rui Qian \qquad Dawen Tian \qquad Wenqi Ren
}
\hypersetup{pdfauthor={Ruoyu Wang, Mingyu Ma, Xintong Liu, Shengyao Zhou, Ying Wang, Rui Qian, Dawen Tian, Wenqi Ren}}

\begin{document}
\maketitle

% =====================================================================
\begin{abstract}
In vision--language--action (VLA) models, action chunking is a key technique for improving robotic manipulation capabilities. However, longer action chunks slow the model's response to new information, whereas shorter chunks are more prone to motion discontinuities due to mode switching. Therefore, selecting the optimal chunk length remains a major challenge. Existing methods based on empirically selected chunk lengths constrain the performance and scalability of VLA models across different manipulation tasks during inference. To address this issue, we propose Interaction-Guided Action Chunking (IGAC), an adaptive action chunking strategy. This strategy determines the initial execution horizon based on the degree of disagreement among candidate actions and uses gripper feedback and wrist-view visual observations to drive a hidden semi-Markov model that adaptively adjusts the execution horizon. Results across multiple simulation environments and real robots demonstrate that our method significantly outperforms existing state-of-the-art methods. The source code and pretrained models will be publicly released upon acceptance.
\end{abstract}

% =====================================================================
\section{Introduction}
\label{sec:intro}

\begin{figure}[t]
  \centering
  \includegraphics[width=\linewidth]{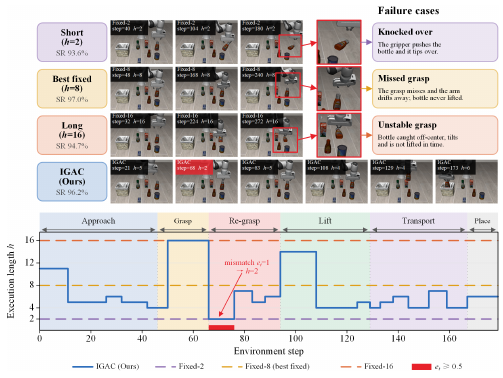}
  \caption{A LIBERO-Object example. The first three rows show failures with fixed horizons ($h=2/8/16$); the last row shows IGAC. Below, the execution horizon varies over time; red intervals indicate interaction events with $e_t\ge 0.5$.}
  \label{fig:teaser}
\end{figure}

Vision--language--action (VLA) models combine pretrained visual and language representations with robot data to generate control actions from images and instructions~\cite{black2025pi05,black2025pi0,ghosh2024octo,kim2025openvla,liu2025rdt,zitkovich2023rt2}. Action chunking, established by imitation learning methods such as ACT~\cite{zhao2023act} and Diffusion Policy~\cite{chi2023diffusion}, predicts multiple future actions and executes a prefix before observing and replanning. Its execution horizon determines how many actions to use. Longer horizons preserve continuity but delay responses to environmental changes and execution errors; shorter horizons incorporate feedback sooner but risk discontinuities from frequent mode switching~\cite{liu2025bid}. Fixed horizons are commonly selected empirically, although tasks differ in their precision, continuity, and feedback requirements. Varying the fixed horizon of GR00T N1.5 on LIBERO~\cite{liu2023libero} and RoboCasa~\cite{nasiriany2024robocasa} reveals different preferred settings across task subsets. Figure~\ref{fig:teaser} illustrates representative failures. Execution state also changes within a task, motivating horizon adaptation to actual interactions.

Existing approaches coordinate continuity and responsiveness through prediction and execution. ACT temporally ensembles overlapping predictions~\cite{zhao2023act}; BID scores backward consistency and forward contrast~\cite{liu2025bid}; SGAC selectively updates actions using historical observations and prediction similarity~\cite{so2025sgac}. RTC overlaps generation and execution asynchronously~\cite{black2025rtc}, while REMAC reduces observation--action mismatch through masked chunking~\cite{wang2026remac}. For horizon selection, AAC uses candidate entropy~\cite{liang2026aac}, AutoHorizon uses action self-attention~\cite{wang2026autohorizon}, and GeoAAC uses denoising geometry~\cite{chen2026geoaac}. However, prediction reliability does not fully describe actual interaction. Approaching, contact, and holding impose different control requirements, and duration affects feedback interpretation. Runtime monitoring also identifies complementary information in predictions and execution~\cite{agia2025unpacking,romer2025failure}. We therefore incorporate interaction state and duration into horizon selection.

We propose Interaction-Guided Action Chunking (IGAC), combining action predictions with observed interaction outcomes. IGAC normalizes disagreement among parallel candidates against successful development executions, assigns higher costs near gripper switches and small motions, and selects the longest prefix within a cumulative budget. A lightweight hidden semi-Markov model (HSMM) combines gripper feedback and wrist-view features from the policy's visual encoder to infer interaction stages and duration. Stable states with low uncertainty allow longer prefixes; stronger mismatch evidence shortens subsequent execution to obtain feedback sooner. IGAC preserves sampled actions and trains no additional neural network.

Our main contributions are as follows:
\begin{itemize}
  \setlength{\itemsep}{0pt}\setlength{\parskip}{0pt}
  \item We analyze how chunk length affects responsiveness, action consistency, and inference efficiency, highlighting the importance of execution state and adaptive horizon selection during VLA inference.
  \item We introduce IGAC, a lightweight algorithm that combines candidate action uncertainty, gripper state, and wrist-view features to drive HSMM inference of interaction states and their duration for adaptive action chunking.
\end{itemize}
\noindent Extensive experiments on LIBERO, RoboCasa, and LIBERO-Pro, together with real robot experiments, demonstrate the effectiveness of our method relative to existing approaches.

% =====================================================================
\begin{figure*}[t]
  \centering
  \includegraphics[width=\textwidth]{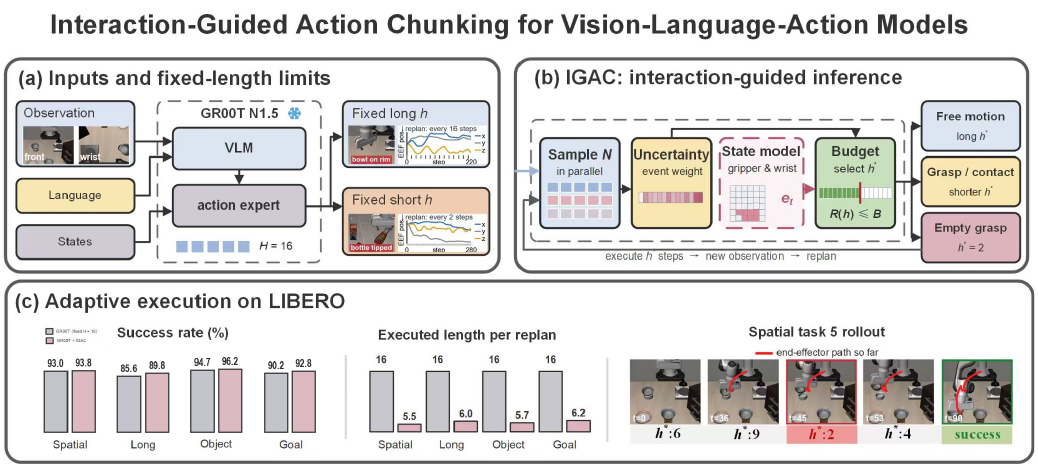}
  \caption{Overview of IGAC. (a) Frozen visual, language, and action modules predict chunks of length $H=16$. (b) Parallel candidates provide event-weighted disagreement costs; gripper and wrist-view evidence inform the budget and lower horizon bound that select the prefix of candidate zero. New feedback affects the next replanning decision. (c) Success rates, mean execution horizons, and a Spatial rollout on LIBERO. Success rates match Tab.~\ref{tab:main}.}
  \label{fig:overview}
\end{figure*}

\section{Related Work}
\label{sec:related}

\subsection{VLA Models and Adaptive Action Chunking}
VLA models generate discrete action tokens~\cite{bu2025univla,kim2025openvla,pertsch2025fast,zitkovich2023rt2} or use diffusion and flow matching heads~\cite{black2025pi05,black2025pi0,ghosh2024octo,hou2025dita,lipman2023flow,liu2025rdt}. Policy adaptation~\cite{kim2025finetuning}, visual subgoals~\cite{zhao2025cotvla}, and temporal motion information~\cite{lin2026hifvla} improve control; MimicGen~\cite{mandlekar2023mimicgen} expands demonstrations, while LIBERO, RoboCasa, and LIBERO-Pro provide varied evaluation conditions~\cite{liu2023libero,nasiriany2024robocasa,zhou2025liberopro}.

Action chunking executes joint action predictions with a receding horizon~\cite{chi2023diffusion,zhao2023act}. BID and SGAC coordinate continuity and responsiveness~\cite{liu2025bid,so2025sgac}; RTC and REMAC address inference latency and observation--action mismatch~\cite{black2025rtc,wang2026remac}. AAC~\cite{liang2026aac}, AutoHorizon~\cite{wang2026autohorizon}, and GeoAAC~\cite{chen2026geoaac} adapt horizons using candidate entropy, action self-attention, and denoising geometry, respectively.

\subsection{Interaction Feedback and Execution State Modeling}
Affordances, active perception, and tactile or force feedback support interaction~\cite{bi2026vlatouch,li2026atvla,liu2026activevla,wu2025afforddp,xue2025reactive,yu2025forcevla}. Explicit HSMM durations capture temporal structure and support manipulation skill modeling~\cite{tanwani2016learning,yu2010hidden}. Runtime monitors use consistency, anomalies, and task progress~\cite{agia2025unpacking,romer2025failure,xu2025can}; Code-as-Monitor, RC-NF, and ViFailback use constraints, conditional densities, and visual symbols~\cite{zeng2026diagnose,zhou2025codeasmonitor,zhou2026rcnf}. REACH and Dejavu guide generation with anomaly histories or execution memory~\cite{ke2026reach,wu2026dejavu}. IGAC infers state and duration from gripper and wrist-view feedback and couples the posterior to prefix budgets and lower bounds, preserving generated actions while adapting replanning times.

% =====================================================================
\section{Method}
\label{sec:method}

IGAC selects execution prefixes using candidate disagreement and HSMM interaction evidence (Figure~\ref{fig:overview}).

\subsection{Action Generation and Stepwise Uncertainty}
At replanning step $t_i$, the policy predicts $A_{t_i}=[a_1,\dots,a_H]$, executes $h_i$ actions, and observes again at $t_{i+1}=t_i+h_i$. We preserve prediction horizon $H$ and action generation, adapting only execution horizon $h_i\in\{1,\dots,H\}$. Below, $t$ denotes the current replanning step and $j$ a relative step within the chunk.

For a flow matching action head~\cite{black2025pi05,black2025pi0,lipman2023flow}, visual and language features $\phi_t$ and proprioception $q_t$ condition the transport of $N$ independent Gaussian noises to candidate chunks through $K$ forward Euler steps:
\begin{multline}
  A_t^{n,(\tau+1/K)}=A_t^{n,(\tau)}+\frac{1}{K}V_\theta\bigl(\tau,\phi_t,A_t^{n,(\tau)},q_t\bigr),\\
  n=0,\dots,N-1,\quad \tau\in\{0,1/K,\dots,1-1/K\}.
  \label{eq:flow}
\end{multline}
All candidates share observations and complete every integration step. Actions $a_j=[\Delta p_j,\Delta r_j,g_j]$ contain three-dimensional translation and rotation increments and binary gripper commands (0: open; 1: close). IGAC executes unchanged actions from candidate zero, $A_t^0$; independent sampling preserves the original chunk distribution.

Following action entropy methods~\cite{liang2026aac}, we quantify candidate dispersion using Gaussian differential entropy for translation and rotation and binary entropy for the gripper:
\begin{equation}
\begin{aligned}
  &E_j^c=\tfrac{1}{2}\log\bigl[(2\pi e)^3\det\Sigma_j^c\bigr],\quad c\in\{p,r\},\\
  &E_j^g=-\sum_{a=0}^{1}p_j(a)\log p_j(a),\quad p_j(1)=n_j/N.
\end{aligned}
\label{eq:entropy}
\end{equation}
$\Sigma_j^c$ is the positive-definite sample covariance, and $n_j$ counts closure commands. Zero-probability terms contribute zero.

\subsection{Channel Calibration and Event-Weighted Costs}
To align channel scales, we calibrate entropies against successful development episodes and take their maximum:
\begin{equation}
\begin{gathered}
  F_c(x)=\frac{1}{M_c}\sum_{m=1}^{M_c}\mathbf{1}[E_m^c\le x],\\
  u_j=\max_{c\in\{p,r,g\}}F_c(E_j^c),\qquad 0\le u_j\le 1.
\end{gathered}
\label{eq:calib}
\end{equation}
$M_c$ is the calibration sample count. Quantiles align scales; the maximum captures disagreement in any channel. The cost $u_j$ is not a failure probability.

Cumulative costs capture uniformly uncertain chunks; gripper switches and small motions receive extra weight:
\begin{equation}
\begin{aligned}
  w_j&=1+\alpha\mathbf{1}[\exists k\in\mathcal{G}:|j-k|\le\Delta]\\
  &\quad+\beta\mathbf{1}[\|\Delta p_j\|<\bar{v}],\qquad R_0(h)=\sum_{j=1}^{h}w_ju_j.
\end{aligned}
\label{eq:cost}
\end{equation}
$\mathcal{G}$ contains candidate-zero gripper switches, $\Delta$ is the event window, and $\bar{v}$ the development median translation magnitude; $\alpha,\beta\ge 0$. Overlapping windows add $\alpha$ once; both increments apply when both conditions hold. Small motion is a feedback heuristic, not evidence of contact. Initially, IGAC recommends the longest prefix satisfying $R_0(h)\le B$. Nonnegative cumulative costs encourage earlier replanning near uncertain events.

\subsection{Interaction Stage and Duration Inference}
Coherent predictions can accompany an empty grasp. Inspired by robot skill modeling~\cite{tanwani2016learning} and HSMMs~\cite{yu2010hidden}, we infer $x_t=(s_t,\rho_t,d_t)$: interaction stage, unresolved mismatch flag, and elapsed control steps. Stages are open/approach ($A$), newly closed with undetermined outcome ($C$), holding ($H_d$), empty grasp ($E$), and release after holding ($R_l$). These stages retain closure and holding context; $\rho_t$ preserves mismatch history through retries.

Only an executed open-to-close command edge $v_t$ enters $C$; repeated closure never resets duration. Exiting $C$ enters $H_d$ with probability $q_{H_d}$ and $E$ otherwise. Empty grasp persists until opening; opening after holding enters $R_l$. Holding has a slip prior of $0.001$ per control step. Unexecuted predictions affect event weighting only.

For duration distribution $p_s(d)$, exit hazard $\eta_s(d)=p_s(d)/\sum_{d'\ge d}p_s(d')$ determines whether to remain and increment duration or transition and reset it to one. Durations are truncated at $D$; command-driven empty-grasp exit has no fitted duration distribution. Entering $E$ sets $\rho=1$. Continuous holding for $W$ steps transfers posterior mass to $\rho=0$ without resetting stage duration.

Stage-specific Gaussian emissions use gripper width, vertical end-effector displacement, and velocity. Because thin-object holding can resemble empty grasp, we also average the policy's wrist-image tokens over a fixed gripper region to obtain $f_t$. The first replanning feature after stable closure becomes $f_{\mathrm{ref}}$, and later observations yield $y_t^{\mathrm{vis}}=\cos(f_t,f_{\mathrm{ref}})$. Holding and empty grasp have separate visual emissions. Proprioception complements visual evidence under viewpoint changes and occlusion.

For new observations $\mathcal{O}_t$ and transition model $T(x\mid x',v_t)$,
\begin{equation}
\begin{aligned}
  L_t(s)&=\prod_{k\in\mathcal{O}_t}p(y_t^{(k)}\mid s),\\
  b_t(x)&=\frac{L_t(s)\sum_{x'}T(x\mid x',v_t)\,b_{t-1}(x')}{Z_t},\\
  e_t&=\sum_{s,d}b_t(s,\rho=1,d).
\end{aligned}
\label{eq:filter}
\end{equation}
$Z_t$ normalizes the posterior. Observations are approximately conditionally independent given stage. Proprioception updates at control frequency; the visual factor enters only upon a new wrist observation at replanning during closure. Evidence $e_t$ aggregates unresolved mass using observations, duration, and retry history.

\subsection{Horizon Selection from State Evidence}

\begin{algorithm}[t]
\caption{Online execution of IGAC}
\label{alg:igac}
\small
\begin{algorithmic}[1]
\Require Frozen policy, calibration statistics, posterior $b$.
\While{the task has not terminated}
  \State Obtain images, proprioception, and language context
  \State Generate $N$ candidates from independent noises
  \State Compute $E_j^c$, $u_j$, $w_j$, and mask $m_j$
  \State Update $b$ with new wrist observation; read $e_t$
  \State Determine $h^*$ using Equations~\eqref{eq:horizon} and~\eqref{eq:lower}
  \For{$j=1,\dots,h^*$}
    \State Execute action $j$ of candidate zero
    \State Update $b$ with executed gripper input\par
      \hspace*{\algorithmicindent}and new proprioception
  \EndFor
\EndWhile
\end{algorithmic}
\end{algorithm}

Let $k_c$ be candidate zero's first predicted open-to-close switch. The mask $m_j=\mathbf{1}[j\le k_c+\Delta]$ covers the interval before retry and the first closure window; without a switch, $m_j=1$ throughout. Holding current evidence $e_t$ fixed, we add feedback cost without changing actions:
\begin{equation}
\begin{gathered}
  R(h;e_t)=\sum_{j=1}^{h}\bigl(w_ju_j+\lambda e_tm_j\bigr),\\
  h_B(e_t)=\max\{h\in\{0,\dots,H\}:R(h;e_t)\le B\}.
\end{gathered}
\label{eq:horizon}
\end{equation}
$\lambda\ge 0$ controls feedback strength; $e_t=0$ recovers Equation~\eqref{eq:cost}. If the first step exceeds the budget, $h_B=0$. A single prefix sum finds the budget boundary. For fixed candidates and parameters, $e_2\ge e_1$ increases costs, yielding $h_B(e_2)\le h_B(e_1)$.

To avoid repeatedly executing negligible motions, we retain a motion-based lower bound $\xi$, relaxed under high evidence. For motion magnitude $M(l)$ combining net translation, composed rotation angle, and gripper switches over the first $l$ actions,
\begin{equation}
\begin{gathered}
  \xi=\min\{l:M(l)>\delta\},\\
  \ell(e_t)=\begin{cases}\xi, & e_t\le\bar{e},\\ \min(\xi,\ell_{\mathrm{fb}}), & e_t>\bar{e},\end{cases}\\
  h^*=\min\bigl(H,\max(h_B(e_t),\ell(e_t),1)\bigr).
\end{gathered}
\label{eq:lower}
\end{equation}
$\bar{e}$ is the feedback threshold and $\ell_{\mathrm{fb}}$ the relaxed lower bound. The lower bound can override the budget within $[1,H]$. For fixed other inputs, $h_B$, $\ell$, and $h^*$ are nonincreasing in evidence.

\subsection{Online Execution and Statistical Calibration}
Algorithm~\ref{alg:igac} separates replanning and control updates. Proprioception and executed gripper inputs update the posterior during execution, but the selected prefix remains unchanged; new evidence affects the next replanning decision.

No additional neural network is trained. Successful development episodes provide $F_c$, $\bar{v}$, and budget $B$; logs provide closure exit durations and $q_{H_d}$, one minus the smoothed empty-grasp frequency. Event weights, windows, and recovery thresholds are preset (Sec.~\ref{sec:exp}).

Scarce empty-grasp segments require physical priors. Offline labeling requires stable closed width below $0.01$ and reopening within 30 steps; future reopening never enters online filtering. Empty-grasp means equally weight empirical estimates and the physical prior $(0.002,0,0.003)$ for width, vertical displacement, and velocity. Standard-deviation floors $(0.003,0.004,0.004)$ prevent overly narrow emissions. Without empty-grasp visual samples, its visual emission uses mean $\mu_{H_d}-\max(3\sigma_{H_d},0.05)$ and standard deviation $2\sigma_{H_d}$, relative to holding statistics. This visual prior, the labeling threshold, slip probability, and hazard cap of $0.5$ are manually specified.

Entropy uses low-dimensional covariances, and the budget requires $O(H)$ additions. Sparse filtering scales linearly with $D$; Sec.~\ref{sec:exp} reports total overhead.

% =====================================================================
\section{Experiments}
\label{sec:exp}

We evaluate IGAC with GR00T N1.5 on LIBERO~\cite{liu2023libero}, RoboCasa~\cite{nasiriany2024robocasa}, and LIBERO-Pro~\cite{zhou2025liberopro}, and examine its applicability using $\pi_{0.5}$~\cite{black2025pi05} and real robots.

\subsection{Simulation Experiments}

\subsubsection{Benchmarks}

\paragraph{LIBERO.}
LIBERO~\cite{liu2023libero} comprises Spatial, Object, Goal, and Long, each containing ten tasks with 50 human teleoperation demonstrations per task.

\paragraph{RoboCasa.}
We use 24 kitchen manipulation tasks from RoboCasa~\cite{nasiriany2024robocasa}, grouped into Relocation (Relo.; ten pick-and-place tasks), Container (Cont.; six cabinet or drawer tasks), Rotation (Rot.; five faucet or stove-knob tasks), and Button (three appliance-button tasks).

\paragraph{LIBERO-Pro.}
LIBERO-Pro~\cite{zhou2025liberopro} evaluates generalization under changed test conditions. We report three levels of object translation along the X axis in its position perturbation subset: x0.2, x0.3, and x0.4.

\subsubsection{Evaluation Details}
Simulation experiments retain the pretrained policy weights. GR00T N1.5 predicts $H=16$ actions and uses the default execution horizon $h=16$. IGAC samples $N=10$ candidates in parallel and always executes candidate zero. All methods use the same backbone and task settings. IGAC adjusts horizons through statistical calibration and preset parameters, as described in Sec.~\ref{sec:method}.

For LIBERO, we evaluate 50 episodes per task with initial-state indices 0--49, using indices 40--49 as development states. For RoboCasa, we evaluate 100 episodes per task and refit statistical parameters on clean development episodes; some parameters, including $\lambda$, retain the LIBERO settings. LIBERO-Pro follows the official protocol of 50 episodes per task and uses LIBERO parameters. Hardware includes NVIDIA H100 PCIe (80~GB) and RTX A6000 (48~GB) GPUs.

\subsubsection{Quantitative Results}

\begin{table*}[t]
  \centering
  \caption{Main results on LIBERO and RoboCasa. Success rate (\%) with GR00T N1.5 as the backbone. Bold: best; underline: second best.}
  \label{tab:main}
  \setlength{\tabcolsep}{4pt}
  \resizebox{\textwidth}{!}{%
  \begin{tabular}{llrrrrrrrrrr}
    \toprule
    \multirow{2}{*}{Type} & \multirow{2}{*}{Method} & \multicolumn{5}{c}{LIBERO} & \multicolumn{5}{c}{RoboCasa} \\
    \cmidrule(lr){3-7}\cmidrule(lr){8-12}
    & & Spatial $\uparrow$ & Object $\uparrow$ & Goal $\uparrow$ & Long $\uparrow$ & Avg. $\uparrow$ & Relo. $\uparrow$ & Cont. $\uparrow$ & Rot. $\uparrow$ & Button $\uparrow$ & Avg. $\uparrow$ \\
    \midrule
    \multirow{5}{*}{Fixed $h$}
    & $h=16$ (default) & 93.0 & 94.7 & 90.2 & 85.6 & 90.9 & 42.1 & 80.3 & 57.6 & \textbf{64.0} & 57.6 \\
    & $h=2$  & 89.6 & 93.6 & 82.0 & 75.6 & 85.2 & 29.6 & 57.0 & 55.8 & 55.0 & 45.1 \\
    & $h=4$  & 93.0 & 93.6 & 91.6 & 85.8 & 91.0 & 37.9 & 71.3 & 55.0 & 61.3 & 52.7 \\
    & $h=8$  & 92.0 & \textbf{97.0} & \underline{92.7} & 85.8 & 91.9 & 42.8 & 80.3 & \underline{58.4} & 63.0 & 58.0 \\
    & $h=12$ & 91.3 & 96.0 & 90.0 & 86.0 & 90.8 & 42.9 & 79.5 & 58.0 & 61.7 & 57.5 \\
    \midrule
    \multirow{3}{*}{Adaptive}
    & AAC~\cite{liang2026aac} (CVPR'2026) & \underline{93.2} & 95.0 & 92.2 & \textbf{90.0} & \underline{92.6} & 47.0 & \underline{85.0} & 57.0 & 63.3 & 60.6 \\
    & AutoHorizon~\cite{wang2026autohorizon} (ECCV'2026) & 90.8 & 95.8 & 92.2 & 85.8 & 91.2 & \textbf{52.0} & \textbf{85.8} & 53.0 & \underline{63.7} & \textbf{62.1} \\
    & Ours & \textbf{93.8} & \underline{96.2} & \textbf{92.8} & \underline{89.8} & \textbf{93.2} & \underline{50.3} & 80.7 & \textbf{61.8} & 63.0 & \underline{61.9} \\
    \bottomrule
  \end{tabular}}
\end{table*}

\begin{figure*}[t]
  \centering
  \includegraphics[width=\textwidth]{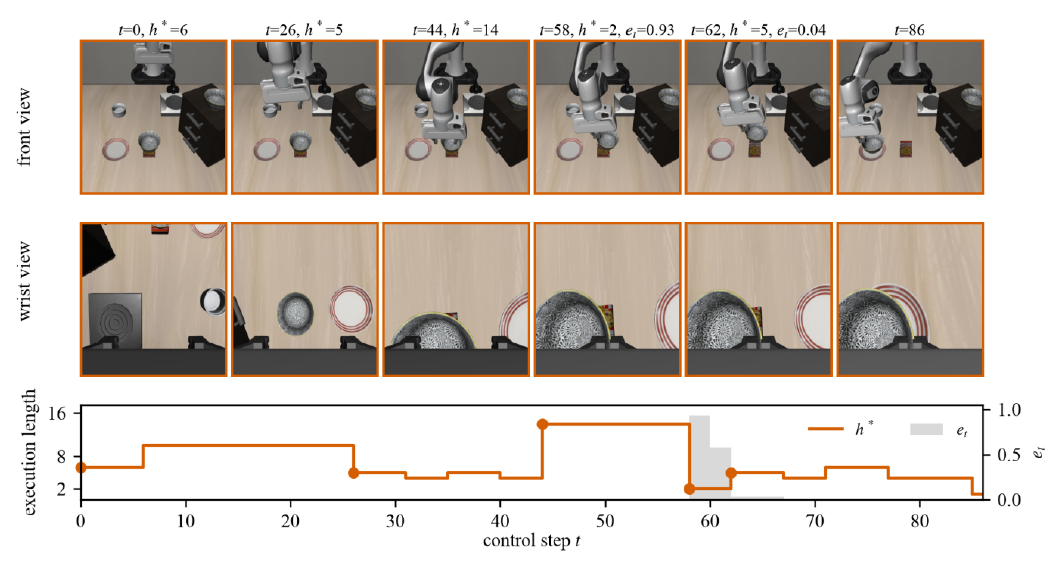}
  \caption{A LIBERO-Spatial rollout. The first two rows show keyframes from the front and wrist cameras. Below, the execution horizon $h^*$ and interaction signal $e_t$ vary with control step.}
  \label{fig:rollout}
\end{figure*}

\begin{figure}[!b]
  \centering
  \includegraphics[width=\linewidth]{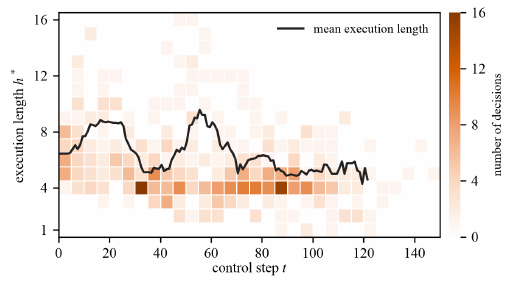}
  \caption{Execution horizon distribution over control steps. Color denotes decision counts; the black line denotes the mean horizon.}
  \label{fig:distribution}
\end{figure}

\begin{figure*}[t]
  \centering
  \includegraphics[width=\textwidth]{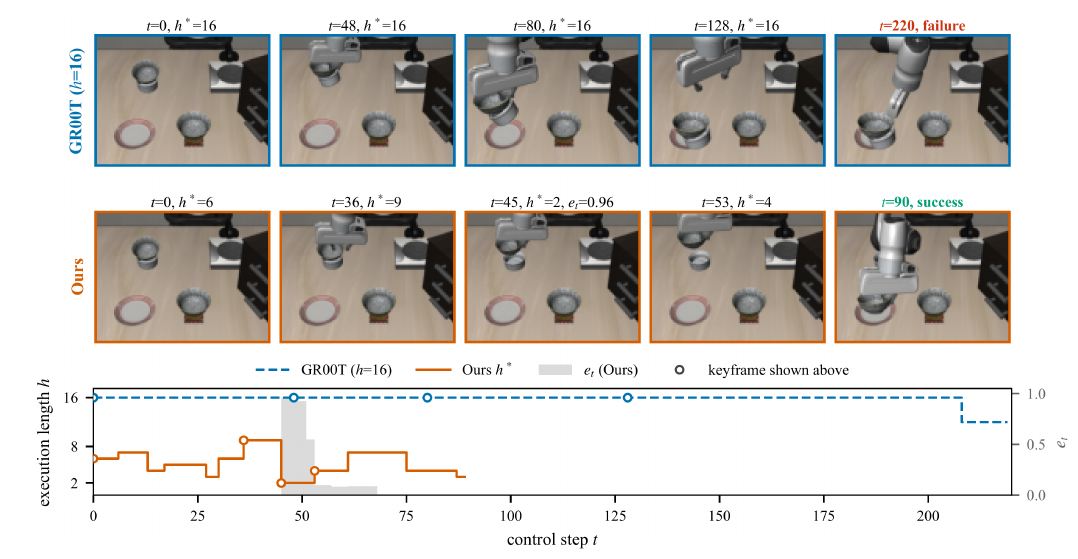}
  \caption{Executions from the same initial state. The task is to pick up the black bowl on the ramekin and place it on the plate. Top: GR00T N1.5 with $h=16$ fails. Middle: IGAC shortens execution when interaction evidence rises and succeeds. Bottom: execution horizons and interaction mismatch evidence.}
  \label{fig:compare}
\end{figure*}

\paragraph{Baselines.}
We compare the default GR00T N1.5 horizon $h=16$, fixed horizons $h\in\{2,4,8,12\}$, and the adaptive methods AAC~\cite{liang2026aac} and AutoHorizon~\cite{wang2026autohorizon}, all with the same backbone. Table~\ref{tab:main} reports success rates by subset. LIBERO averages its four suites equally; RoboCasa weights groups by their task counts. Throughout, bold and underlined values indicate the best and second-best results, respectively, with identical marking for ties.

\paragraph{Comparison with the original GR00T N1.5.}
On LIBERO, IGAC improves mean success from 90.9\% to 93.2\%, with gains on all four suites. Long improves most, from 85.6\% to 89.8\%. On RoboCasa, weighted mean success increases from 57.6\% to 61.9\%. Relocation improves from 42.1\% to 50.3\%, and Rotation from 57.6\% to 61.8\%. Container improves slightly, whereas Button decreases from 64.0\% to 63.0\%. Gains primarily occur in groups involving grasping and object manipulation.

\paragraph{Comparison with fixed and adaptive horizons.}
Preferred fixed horizons vary by task group: Object and Goal perform best with $h=8$, Long and Relocation with $h=12$, and Button with $h=16$. At $h=2$, mean success is only 85.2\% and 45.1\% on the two benchmarks, showing that frequent replanning does not necessarily improve execution. IGAC exceeds every fixed setting in benchmark means and the best fixed setting in six of eight task groups. Among adaptive methods, IGAC achieves 93.2\% on LIBERO, above AAC (92.6\%) and AutoHorizon (91.2\%), but slightly trails AutoHorizon on RoboCasa (61.9\% versus 62.1\%). AAC leads on Long, while AutoHorizon leads on Relocation and Container, indicating that different execution signals suit different task conditions.

\paragraph{Results on LIBERO-Pro.}
Table~\ref{tab:pro} compares methods separately for each backbone. With GR00T N1.5, IGAC improves mean success from 0.93\% to 3.50\%, close to AAC's 3.47\%. IGAC slightly trails AAC at x0.2 and achieves 0.50\% at x0.3, while all methods fail at x0.4. With $\pi_{0.5}$, IGAC exceeds the alternatives at all three levels, improving mean success from 30.87\% to 35.13\%. Gains over the original policy are 6.8, 4.5, and 1.5 percentage points as perturbations increase. Strong position shifts still substantially reduce success, and horizon adaptation only partly mitigates this difficulty.

\subsubsection{Qualitative Results}

\paragraph{Horizon selection during execution.}
Figure~\ref{fig:rollout} shows a LIBERO-Spatial episode. Away from the object, IGAC selects 6--10 steps; during approach at steps 26--44, it reduces the horizon to 4--5. After selecting a 14-step prefix at step 44, the policy replans at step 58, where $e_t=0.93$ and the horizon drops to two. At step 62, evidence decreases to 0.04 and the horizon returns to five. The task completes at step 86.

\paragraph{Distribution of horizon decisions.}
Figure~\ref{fig:distribution} summarizes 25 Spatial episodes in which IGAC succeeds and fixed $h=16$ fails. The 501 decisions have a mean horizon of 5.4; horizons four and five account for 52\%. The temporal distribution also varies: the mean is approximately 8.5 at steps 10--25, decreases to 5.5 at steps 30--45, rises to 8.7 at steps 50--60, and subsequently remains at 5--6.

\paragraph{Comparison of execution processes.}
Figure~\ref{fig:compare} compares executions from the same initial state. The fixed $h=16$ policy has not completed the task by step 220. IGAC selects 3--9 steps during the first 45 steps. When mismatch evidence rises to 0.96 at step 45, it selects a horizon of two for four consecutive decisions. At step 53, evidence falls to 0.10 and the horizon returns to four. The task completes at step 90.

\begin{figure}[t]
  \centering
  \includegraphics[width=\linewidth]{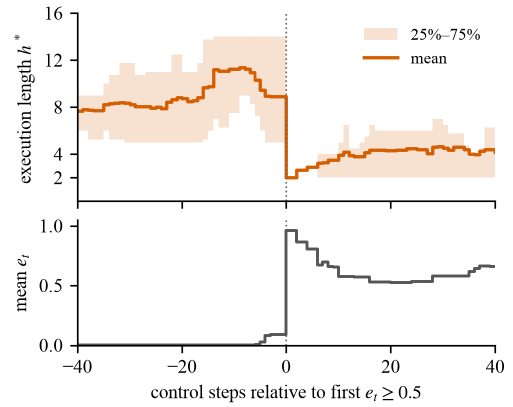}
  \caption{Horizons around the first $e_t\ge 0.5$ event in 30 episodes. Top: mean horizon and the 25th--75th percentile interval. Bottom: mean interaction signal. Zero marks the first threshold crossing.}
  \label{fig:horizon}
\end{figure}

\paragraph{Horizons before and after rising evidence.}
Across the four LIBERO suites, IGAC succeeds and fixed $h=16$ fails in 112 episodes; 30 of them contain $e_t\ge 0.5$. Figure~\ref{fig:horizon} aligns these episodes at the first threshold crossing. The mean horizon at the preceding decision is 8.9, every horizon at the crossing is two, and the mean remains below five over the next 40 steps. The remaining 82 episodes never cross this threshold; these statistics alone cannot establish whether interaction feedback contributes in those episodes.

\subsubsection{Scalability and Efficiency}

\begin{table}[t]
  \centering
  \caption{Results on LIBERO-Pro under position perturbations. Success rate (\%), compared within each backbone. Bold: best; underline: second best.}
  \label{tab:pro}
  \small
  \setlength{\tabcolsep}{3.2pt}
  \resizebox{\linewidth}{!}{%
  \begin{tabular}{llrrrr}
    \toprule
    \multirow{2}{*}{Model} & \multirow{2}{*}{Method} & \multicolumn{3}{c}{Perturbation level} & \multirow{2}{*}{Avg. $\uparrow$} \\
    \cmidrule(lr){3-5}
    & & x0.2 $\uparrow$ & x0.3 $\uparrow$ & x0.4 $\uparrow$ & \\
    \midrule
    \multirow{4}{*}{\makecell[l]{GR00T\\N1.5}}
    & Vanilla & 2.6 & \underline{0.2} & \textbf{0.0} & 0.93 \\
    & \makecell[l]{AAC~\cite{liang2026aac}\\(CVPR'2026)} & \textbf{10.4} & 0.0 & \textbf{0.0} & \underline{3.47} \\
    & \makecell[l]{AutoHorizon~\cite{wang2026autohorizon}\\(ECCV'2026)} & 6.2 & 0.0 & \textbf{0.0} & 2.07 \\
    & Ours & \underline{10.0} & \textbf{0.5} & \textbf{0.0} & \textbf{3.50} \\
    \midrule
    \multirow{4}{*}{\makecell[l]{$\pi_{0.5}$\\\cite{black2025pi05}}}
    & Vanilla & 53.2 & 29.9 & 9.5 & 30.87 \\
    & \makecell[l]{AAC~\cite{liang2026aac}\\(CVPR'2026)} & \underline{58.6} & \underline{33.6} & \underline{10.2} & \underline{34.13} \\
    & \makecell[l]{AutoHorizon~\cite{wang2026autohorizon}\\(ECCV'2026)} & 56.0 & 33.2 & 9.8 & 33.00 \\
    & Ours & \textbf{60.0} & \textbf{34.4} & \textbf{11.0} & \textbf{35.13} \\
    \bottomrule
  \end{tabular}}
\end{table}

\paragraph{Different backbones.}
We use the official $\pi_{0.5}$~\cite{black2025pi05} checkpoint \texttt{pi05\_libero}, with prediction horizon $H=10$ and default execution horizon $h=5$. In Tab.~\ref{tab:pi05}, IGAC achieves 97.0\% mean success, above the original policy's 96.3\% and slightly above AutoHorizon's 96.9\%. IGAC leads on Spatial and ties AAC for the best Object result; AutoHorizon leads on Goal and Long. Relative to the original policy, IGAC improves Long by 2.0 percentage points but reduces Goal by 0.1 points. Together with Tab.~\ref{tab:pro}, these results support applicability across backbones, with task-dependent gains.

\paragraph{Computational efficiency.}
Parallel sampling reduces serial waiting, but each candidate still requires multiple action generation steps. Additional overhead includes CPU state filtering and a separate wrist-image encoding at each replanning step in the current implementation. On an H100, one GR00T N1.5 inference takes 69.0~ms, compared with 177.5~ms for IGAC ($N=10$), approximately $2.57\times$ longer. On LIBERO-Spatial, IGAC averages 21.3 inference calls per episode with a mean horizon of 5.27. Fixed $h=4$ and $h=12$ require 28.8 and 9.7 calls, respectively. Although IGAC's call count lies between these fixed settings, its higher per-call latency prevents inferring faster end-to-end execution from these results.

\subsection{Real Robot Experiments}

\begin{table}[t]
  \centering
  \caption{Results of $\pi_{0.5}$ on LIBERO. Success rate (\%). Bold: best; underline: second best.}
  \label{tab:pi05}
  \small
  \setlength{\tabcolsep}{2.6pt}
  \resizebox{\linewidth}{!}{%
  \begin{tabular}{llrrrrr}
    \toprule
    \multirow{2}{*}{Model} & \multirow{2}{*}{Method} & \multicolumn{4}{c}{LIBERO} & \multirow{2}{*}{Avg. $\uparrow$} \\
    \cmidrule(lr){3-6}
    & & Spatial $\uparrow$ & Object $\uparrow$ & Goal $\uparrow$ & Long $\uparrow$ & \\
    \midrule
    \multirow{4}{*}{\makecell[l]{$\pi_{0.5}$\\\cite{black2025pi05}}}
    & Vanilla ($h=5$) & \underline{98.5} & 98.7 & \underline{97.5} & 90.4 & 96.3 \\
    & \makecell[l]{AAC~\cite{liang2026aac}\\(CVPR'2026)} & 98.2 & \textbf{99.0} & 97.2 & 92.0 & 96.6 \\
    & \makecell[l]{AutoHorizon~\cite{wang2026autohorizon}\\(ECCV'2026)} & 98.2 & \underline{98.9} & \textbf{97.8} & \textbf{92.6} & \underline{96.9} \\
    & Ours & \textbf{99.2} & \textbf{99.0} & 97.4 & \underline{92.4} & \textbf{97.0} \\
    \bottomrule
  \end{tabular}}
\end{table}

\begin{table}[t]
  \centering
  \caption{Results on real-world tasks. Success rate (\%) over 20 trials per task and method. Bold: best; underline: second best.}
  \label{tab:real}
  \small
  \setlength{\tabcolsep}{4pt}
  \resizebox{\linewidth}{!}{%
  \begin{tabular}{llrrrr}
    \toprule
    \multirow{2}{*}{Model} & \multirow{2}{*}{Method} & \multicolumn{3}{c}{Real-world tasks} & \multirow{2}{*}{Avg. $\uparrow$} \\
    \cmidrule(lr){3-5}
    & & Cup $\uparrow$ & Banana $\uparrow$ & Cube $\uparrow$ & \\
    \midrule
    \multirow{4}{*}{\makecell[l]{GR00T\\N1.5}}
    & Vanilla & 55.0 & 75.0 & 65.0 & 65.0 \\
    & \makecell[l]{AAC~\cite{liang2026aac}\\(CVPR'2026)} & \textbf{80.0} & \underline{80.0} & \underline{70.0} & 76.7 \\
    & \makecell[l]{AutoHorizon~\cite{wang2026autohorizon}\\(ECCV'2026)} & \underline{75.0} & \textbf{85.0} & \textbf{75.0} & \underline{78.3} \\
    & Ours & \textbf{80.0} & \textbf{85.0} & \textbf{75.0} & \textbf{80.0} \\
    \bottomrule
  \end{tabular}}
\end{table}

\begin{figure}[t]
  \centering
  \includegraphics[width=\linewidth]{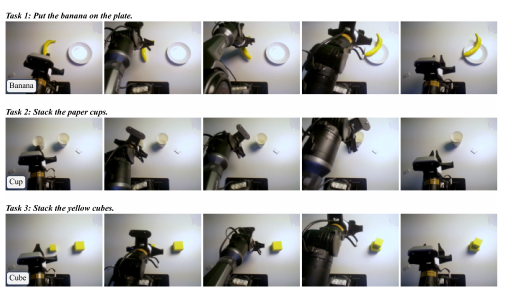}
  \caption{Three real robot tasks: placing a banana, stacking paper cups, and stacking cubes. Each row progresses from initialization through approach, grasping, placement, and completion.}
  \label{fig:real}
\end{figure}

\begin{figure}[t]
  \centering
  \includegraphics[width=\linewidth]{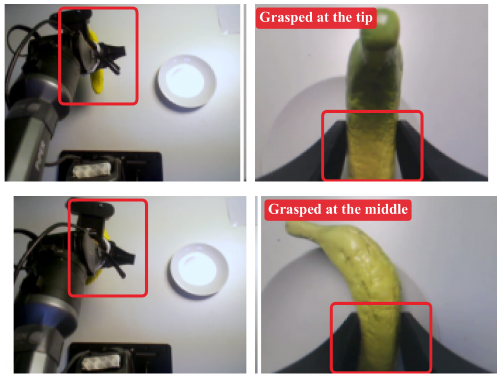}
  \caption{Grasp locations in the banana task. The original GR00T policy grasps the tip (top row), while IGAC grasps the middle (bottom row). Columns show external and wrist views.}
  \label{fig:grasp}
\end{figure}

\subsubsection{Experimental Setup}
We use an AgileX PiPER arm, a Hikvision 1080p fixed-focus camera, and GR00T N1.5. We collect 45 demonstrations per task and fine-tune the policy for 20,000 steps on an H100, then freeze it to compare execution methods. Each method receives 20 trials per task. Fine-tuning adapts the backbone to the real tasks; IGAC itself trains no additional neural network.

\subsubsection{Tasks}
We evaluate three tabletop tasks involving cups, a banana, and cubes. Figure~\ref{fig:real} shows each task from initialization through approach, grasping, placement, and completion. Figure~\ref{fig:grasp} compares grasp locations in the banana task.

\subsubsection{Results}
In Tab.~\ref{tab:real}, IGAC achieves 80.0\% mean success, corresponding to 48 successes in 60 trials across three tasks. The original policy, AAC, and AutoHorizon achieve 39, 46, and 47 successes, respectively. IGAC ties AAC for the best cup result and AutoHorizon for the best banana and cube results. Gains over the original policy are 25, 10, and 10 percentage points, respectively. IGAC has the highest average success, but its advantage over AutoHorizon amounts to only one successful trial.

% =====================================================================
\section{Conclusion}
\label{sec:conclusion}

We propose IGAC, an interaction-guided action chunking strategy that accounts for changes in the robot's execution state as a task progresses. The method constructs prefix costs from candidate disagreement and event locations, then uses an HSMM to combine gripper feedback, wrist-view observations, and stage duration, incorporating unresolved interaction mismatch into horizon selection. IGAC preserves the policy's weights and predicted actions, adapting chunk execution to actual interactions by changing when observations and replanning occur.

Results across simulation benchmarks, two VLA backbones, and real robots support the effectiveness of this execution strategy. IGAC exceeds the compared fixed settings in mean success on LIBERO and RoboCasa and achieves the highest averages with $\pi_{0.5}$ and on the real tasks. Performance still varies: AAC leads on LIBERO-Long, and AutoHorizon slightly exceeds IGAC's RoboCasa mean. These results show that interaction state informs horizon selection, while tasks differ in their feedback timing requirements.

The method remains limited by state estimation and inference overhead. Strong position perturbations substantially reduce success, empty-grasp visual emissions rely on manual priors, and parallel sampling and wrist encoding increase per-call latency. Reusing visual features, reducing candidate sampling costs, and evaluating state and duration estimation across more interaction types could further clarify how execution horizons affect feedback quality and manipulation performance.

\section*{LLM Usage Statement}
We used large language models only to polish the English, check grammar, and improve the clarity of the manuscript. The method, experiments, analysis, and conclusions are the authors' own work. The authors reviewed all language revisions and take full responsibility for the final manuscript.

% =====================================================================

\end{document}